\documentclass[11pt]{article}

\usepackage[preprint]{acl}

\usepackage{times}
\usepackage{latexsym}
\usepackage[T1]{fontenc}
\usepackage[utf8]{inputenc}
\usepackage{microtype}
\usepackage{inconsolata}
\usepackage{graphicx}
\usepackage{xcolor}
\usepackage{colortbl}
\definecolor{hareestint}{HTML}{FBF1EB}
\definecolor{baselinetint}{HTML}{F3F3F3}
\usepackage{booktabs}
\usepackage{adjustbox}

\usepackage{algorithm}
\usepackage[noend]{algpseudocode}

\title{HAREES: Harness Optimization for On-Device Reasoning Models}

\author{Kenan Alkiek \\
  School of Information \\
  University of Michigan \\
  Ann Arbor, MI 48109, USA \\
  \texttt{kalkiek@umich.edu} \\\And
  Moontae Lee \\
  SNU-LG AI Research Center \\
  Seoul, South Korea \\
  \texttt{moontae.lee@lgresearch.ai} \\\And
  David Jurgens \& V.G.Vinod Vydiswaran \\
  School of Information \\
  University of Michigan \\
  Ann Arbor, MI 48109, USA \\
  \texttt{\{jurgens,vgvinodv\}@umich.edu} \\}

\begin{document}
\maketitle

\begin{abstract}

Thinking before answering makes small open-weight models more accurate but adds minutes of latency per question on consumer hardware such as a laptop, where the models run privately at no cost per token. Prior methods make thinking more efficient, for example by skipping thinking on easy questions or stopping thinking early. We show that thinking on small open-weight models corrects only a minority of answers, with widely varying amounts of thinking, so most of the latency of thinking adds no accuracy. We therefore formulate reasoning on a device as spending latency only where thinking adds accuracy. We introduce HAREES, a harness that treats latency as a single budget shared by all efficiency decisions of a frozen small reasoning model, such as whether and how long to think, and learns to allocate the budget with classifiers on the model's hidden states. HAREES matches the accuracy of full thinking 2.8 times as fast on average, against at most 1.4 times for the prior methods we evaluate. And at the same mean latency, HAREES is 6 to 8 points more accurate than the prior methods.

\end{abstract}

\section{Introduction}
\label{sec:intro}

Running a small language model locally, for example on a laptop, has several advantages over calling a frontier model through a cloud API. A cloud API charges for every token, and frontier models currently cost up to \$40 per million output tokens \citep{anthropic2026pricing, openai2026pricing}, while a local model answers at no cost per token. A local model also keeps the user's data private, since questions and documents do not have to leave the device \citep{xuOnDeviceLanguageModels2024, Zheng_2025}. Small models also use far less energy per answer than frontier models \citep{mlenergy-neuripsdb25}, while the energy demand of AI is already a major concern for sustainability \citep{Luccioni_2024}.

However, small open-weight models are less accurate than frontier models. A common way to raise the accuracy of small models is to let the model think before answering \citep{wei2023chainofthoughtpromptingelicitsreasoning, deepseekai2025deepseekr1incentivizingreasoningcapability}. For example, on the AIME 2024 mathematics competition, Qwen 3 8B scores 29.1\% with thinking off and 76.0\% with thinking \citep[Tables 17 and 18]{qwen3technicalreport}, close to the 79.8\% of DeepSeek-R1 \citep[Table 4]{deepseekai2025deepseekr1incentivizingreasoningcapability}, which has more than 80 times as many parameters. Thinking also helps beyond mathematics. In our experiments with Qwen 3.5 9B and Gemma 4 12B, thinking raises accuracy by 29.4 points on average across medical exam questions, clinical calculations and questions from 14 subjects. Accordingly, many small open-weight model families now ship with thinking as the default setting \citep{qwenQwen35_9BModelCard2026, nvidiaNemotron3NanoModelCard2025}.

Yet on a device, thinking makes each answer much slower, because small reasoning models write long reasoning traces \citep{sui2025stopoverthinking}, often longer than those of larger models in the same family \citep[Table 2]{yang2026speculativethinkingenhancingsmallmodel}. On a laptop or a single GPU, each token is also slow to generate, because the model must read all of its weights from memory for every token \citep{bondarenkoEfficientReasoningEdge2026}. In our experiments with Qwen 3.5 9B on one GPU, for example, a MedQA question \citep{jinWhatDiseaseDoes2021} takes 0.2 seconds with thinking off and 128 seconds with thinking, during which the model generates 4,654 thinking tokens on average. A user who runs the model locally therefore has to choose between a quick answer that is often wrong and a more accurate answer after a wait of over two minutes. 
In our experiments, thinking corrects an answer on only 33\% of questions, and 19\% of those questions need only the first 256 thinking tokens. Thinking only on the questions where it helps would reduce the mean latency from 174 to 56 seconds per question with no loss in accuracy. Therefore, on a device, most of the minutes spent thinking add nothing to the answer, even though thinking raises overall accuracy. From this, we formulate the problem on a device as maximizing accuracy at a target latency by spending latency only on the questions where thinking helps, with the fewest thinking tokens each of those questions needs.

\begin{figure}[t]
\centering
\includegraphics[width=0.85\columnwidth]{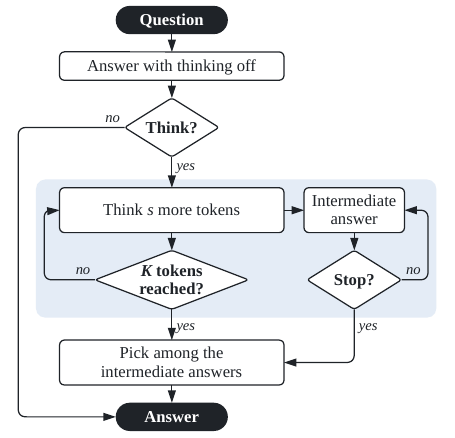}
\caption{HAREES on one question. HAREES answers with thinking off first and thinks (shaded) only if a probe on the model's hidden state predicts that thinking will help. While the model thinks, a second probe stops thinking once an intermediate answer is predicted to be right. HAREES learns all of its decisions jointly for the highest accuracy at a target latency.}
\label{fig:overview}
\end{figure}

Here, we introduce HAREES (Harness for Adaptive Reasoning with Early Exit from States), a harness that maximizes the accuracy of a frozen small reasoning model on a device at a target latency. HAREES treats latency as a single budget shared by all efficiency decisions, and learns the hyperparameters and optimizes the decisions jointly. Figure~\ref{fig:overview} shows the steps HAREES takes on one question. HAREES first has the model answer with thinking off, which takes under a second. A probe on the model's hidden state after that answer predicts whether thinking would help, and the model thinks only if the probe predicts that it would. While the model thinks, HAREES regularly asks for an intermediate answer, the answer the model would give if thinking ended at that point \citep{yangDynamicEarlyExit2026}. A second probe on the hidden state after each intermediate answer predicts whether the answer is right, and HAREES stops thinking once an answer is predicted to be right and returns the answer most likely to be right.

Prior work makes thinking more efficient in several ways. Some methods skip thinking on easy questions \citep{liangThinkSwitcherWhenThink2025, zhangAdaptThinkReasoningModels2025, liuDiffAdaptDifficultyAdaptive2025}, and others cap thinking at a fixed thinking budget \citep{muennighoff2025s1} or stop once an intermediate answer seems likely to be right \citep{yangDynamicEarlyExit2026, zhangReasoningModelsKnow2025}. Judged by the highest accuracy at a target latency on a device, prior methods make different trade-offs between accuracy and latency. When the efficiency decisions share one latency budget, the best setting of each decision depends on the others. For example, stopping thinking earlier shortens the latency of each question that thinks, which leaves budget for thinking on more questions, and thinking on more questions in turn changes how early thinking should stop. Because of this dependence, optimizing the same hyperparameters separately gives lower accuracy at the same latency than optimizing them jointly.

We evaluate HAREES with two open-weight reasoning models, Qwen 3.5 9B \citep{qwenQwen35_9BModelCard2026} and Gemma 4 12B \citep{gemma4TechnicalReport2026}, on medical exam questions from MedQA \citep{jinWhatDiseaseDoes2021}, clinical calculations from MedCalc-Bench \citep{NEURIPS2024_99e81750} and questions from 14 subjects in MMLU-Pro \citep{NEURIPS2024_ad236edc}. Averaged over the models and datasets, HAREES matches the accuracy of full thinking 2.8 times as fast. Baselines that skip thinking on some questions or minimize thinking tokens are at most 1.4 times as fast. At the same mean latency, HAREES is also 6 points more accurate than a thinking budget \citep{muennighoff2025s1} and 7 to 8 points more accurate than DEER \citep{yangDynamicEarlyExit2026}, which stops thinking early but thinks on every question, and than methods that only skip thinking. Because HAREES leaves the model's weights unchanged, fitting HAREES to a new model or task needs only questions with known answers. Upon publication, we will release HAREES as open-source code that runs with local runtimes such as llama.cpp, along with our data. Our contributions are threefold: (1) we formulate reasoning on a device as maximizing accuracy at a target latency, based on a characterization of how thinking changes accuracy and latency for small reasoning models (Section~\ref{sec:properties}), (2) we introduce HAREES, a harness that learns how to allocate the latency budget of a frozen model to maximize accuracy (Section~\ref{sec:harees}), and (3) we show that HAREES is more accurate at the same mean latency than prior methods and than optimizing its hyperparameters separately (Sections~\ref{sec:results} and~\ref{sec:analysis}).

\section{Related work}
\label{sec:related}

\paragraph{Whether to think.} Methods for deciding whether to think predict which questions need thinking and think only on the questions predicted to need thinking. Some methods fine-tune the model to decide whether to think \citep{fangThinklessLLMLearns2025, zhangAdaptThinkReasoningModels2025, tuLearningWhenThink2025}. Others keep the model frozen and predict from the model's representation of the question whether to switch thinking on \citep{liangThinkSwitcherWhenThink2025}, which of several token limits to use \citep{liuDiffAdaptDifficultyAdaptive2025}, or whether to skip a chain of thought whose answer a probe can already predict \citep{ashokLanguageModelsCan2025}. HAREES instead treats whether to think as one of several efficiency decisions that share a single latency budget, and learns the decisions together for the highest accuracy at a target latency on a device.

\paragraph{When to stop thinking.} Reasoning models often reach the right answer long before thinking ends and spend the remaining tokens checking the answer \citep{chenNOTThinkThat2025}. Methods for deciding when to stop either end thinking after the same number of tokens on every question \citep{muennighoff2025s1} or stop once a signal during thinking suggests that the answer will not change. The signal can be the model's confidence in an intermediate answer \citep{yangDynamicEarlyExit2026}, agreement between successive intermediate answers \citep{fuEfficientlyScalingLLM2025, liuAnswerConvergenceSignal2025}, or the model's hidden states during thinking \citep{zhangReasoningModelsKnow2025, wuThoughtCalibrationEfficient2025, liuNEATNeuronBasedEarly2026}. HAREES instead treats when to stop as one of several efficiency decisions that share a single latency budget, and learns the decisions together for the highest accuracy at a target latency on a device.

\paragraph{Hidden states and correctness.} Probes on a model's hidden states can predict whether the model's answer will be right \citep{azariaInternalStateLLM2023, orgadLLMsKnowMore2025}. Some probes read the hidden state before the model answers, at the end of the question \citep{lugoloobiLLMsEncodeTheir2026} or before and partway through a chain of thought \citep{afzalKnowingSayingLLM2025}, and are used to route questions or to decide whether to think. Others read the hidden state after the model writes an answer, where the prediction is most accurate \citep{orgadLLMsKnowMore2025}, including after the intermediate answers of a reasoning model \citep{zhangReasoningModelsKnow2025}. These probes are usually evaluated by how accurately they predict whether an answer is right. HAREES instead sets the thresholds of its probes for the accuracy of the whole harness at a target latency.

\section{Experimental setup}
\label{sec:setup}

\begin{figure*}[t]
\centering
\includegraphics[width=\textwidth]{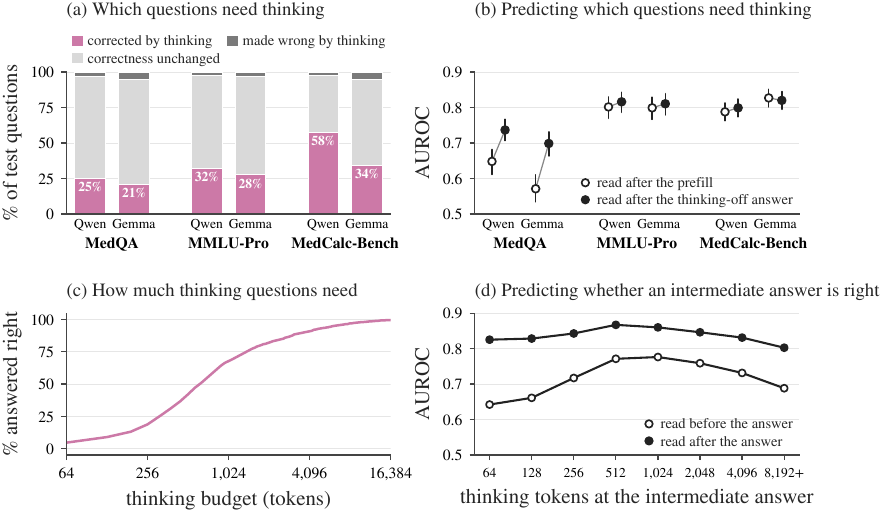}
\caption{When thinking helps and when an intermediate answer is right, on the test split. (a)~Share of questions on which thinking corrects the thinking-off answer, per model and dataset. Thinking corrects the answer on 21 to 58\% of questions, and on nearly all other questions thinking does not change whether the answer is right. (b)~AUROC of a probe predicting whether a question needs thinking, read after the prefill or after the thinking-off answer, with 95\% bootstrap intervals. (c)~Cumulative share of questions that need thinking whose answer is right, and stays right, by each thinking budget, averaged over models and datasets. Some questions are answered right within 256 thinking tokens (19\%), and others are still not right after 2,048 (18\%). (d)~AUROC of a probe predicting whether an intermediate answer is right, read before or after the answer, averaged over models and datasets. The probe read after the answer is more accurate at every number of thinking tokens.}
\label{fig:properties}
\end{figure*}

Every method runs the same frozen reasoning models on the same open-ended questions, with the same prompt and judge.

\paragraph{Models and datasets.} We use two open-weight reasoning models from different families, Qwen 3.5 9B \citep{qwenQwen35_9BModelCard2026} and Gemma 4 12B \citep{gemma4TechnicalReport2026}. Each model switches thinking on or off with a flag in its chat template, so thinking off and full thinking share the same weights and prompt. We run each question once, with each model card's default sampling settings and at most 32,768 thinking tokens. The questions come from MedQA (US), which contains medical licensing-exam questions \citep{jinWhatDiseaseDoes2021}, and MMLU-Pro, which contains exam questions in 14 subjects such as law, health and physics \citep{NEURIPS2024_ad236edc}. We also use MedCalc-Bench v1.2, which asks for clinical scores computed from a patient note \citep{NEURIPS2024_99e81750}. MedQA and MMLU-Pro are multiple-choice, but we remove the answer options and ask each question open-ended, so the model writes its answer instead of picking from a list. The prompt asks for a short answer. Because the answers are free text, a judge model, Qwen 3.8 27B, marks each answer right or wrong against the reference, counting synonyms and abbreviations as right. We split each dataset into train, validation and test sets, which we use to train the probes, select hyperparameters and report results, respectively.

\paragraph{Baselines.} We evaluate three categories of baselines: (i) methods that answer every question the same way (thinking off and full thinking), (ii) methods that skip thinking on some questions (as in ThinkSwitcher and DiffAdapt) and (iii) methods that minimize the thinking tokens each question uses (as in s1 and DEER). For a fair comparison, each baseline uses the same probes and intermediate answers as HAREES. We sweep the hyperparameter of each method and compare all methods by the accuracy each reaches at the same latency on the device. (i) Thinking off answers every question without thinking, and full thinking answers every question after the model ends its thinking. (ii) The question probe and the thinking-off probe skip thinking on questions where a probe predicts that thinking will not help. Each probe is a logistic regression on one of the model's hidden states, trained to predict whether thinking will turn a wrong thinking-off answer into a right one, and a question predicted to need thinking goes to full thinking. The question probe reads the hidden state after the prefill of the question, as ThinkSwitcher and DiffAdapt do \citep{liangThinkSwitcherWhenThink2025, liuDiffAdaptDifficultyAdaptive2025}, and the thinking-off probe reads the hidden state after the thinking-off answer, as HAREES does. (iii) A thinking budget gives every question the same number of thinking tokens, in multiples of 512, and then prompts the model for its answer \citep{muennighoff2025s1}. DEER stops thinking at the first intermediate answer whose confidence passes a threshold \citep{yangDynamicEarlyExit2026}, and we apply DEER's rule to the intermediate answers that HAREES asks for rather than at words such as ``Wait''.  Finally, as an upper bound, we also show the accuracy-latency trade-off for the perfect harness that returns the thinking-off answer when that answer is right, and otherwise stops thinking at the first intermediate answer after which every later answer is right. 

\paragraph{Evaluation and metrics.} We evaluate each method by how its accuracy trades off against its latency. Accuracy is the share of test questions that the judge marks right, and latency is the mean seconds per question from sending the question to receiving the final answer. Every step a method takes counts toward its latency, including its intermediate answers and probe reads. Most prior work reports the cost of thinking in thinking tokens \citep{muennighoff2025s1, zhangReasoningModelsKnow2025, liangThinkSwitcherWhenThink2025, zhangAdaptThinkReasoningModels2025}, and on a device the latency of thinking grows almost in proportion to its tokens. Intermediate answers are the exception. Each intermediate answer adds tokens but almost no seconds, because the answer is generated in parallel with the thinking and shares the thinking's reads of the model's weights \citep{bondarenkoEfficientReasoningEdge2026}. We compute each latency from per-token times measured in llama.cpp on one NVIDIA RTX A6000, one question at a time. On 100 MedQA questions per model that we also timed end to end, the computed latency differs from the measured latency by 0.1 seconds or less on average, for runs that take about 140 seconds with Qwen and 160 seconds with Gemma.

\paragraph{Comparison protocol.} We compare methods by the accuracy each method reaches at each latency. Most methods have a hyperparameter that trades accuracy for latency, a thinking budget or a threshold for the baselines and the target latency, a limit on mean latency, for HAREES. Varying the hyperparameter traces a curve of accuracy against latency, and thinking off and full thinking each give a single point, at the fast and the slow ends of the curves. To compare speed, we report how many times as fast as full thinking a method reaches the accuracy of full thinking. To compare accuracy, we report how much more accurate one method is than another at the same latency, averaged over latencies between thinking off and full thinking. Because latencies range from under a second to a few minutes, we take the average on a log scale of latency.

\section{Properties of on-device reasoning models}
\label{sec:properties}

The design of a harness depends on how a reasoning model behaves on a device.

\paragraph{Thinking is needed on only 33\% of questions.} Thinking raises accuracy for every model and dataset, by 29.4 points on average (Figure~\ref{fig:properties}a). The gain comes from the 33\% of questions that need thinking, which the model answers wrong with thinking off and right after full thinking. Nearly all other questions get the same result either way, most often a wrong answer regardless, so full thinking adds minutes of latency to such questions without changing the answer. Thinking only on the questions that need thinking would cut the mean latency from 174\,s to 56\,s per question with no loss in accuracy, but which questions need thinking is known only in hindsight.

\paragraph{A probe after a quick thinking-off answer predicts which questions need thinking.} To predict which questions need thinking, a probe can read the model's hidden state after the prefill of the question or after a thinking-off answer. After a thinking-off answer, the probe reaches an AUROC (where 0.5 is chance and 1 is perfect) of 0.70 to 0.82 across models and datasets (Figure~\ref{fig:properties}b). After the prefill, the probe is about as accurate on MMLU-Pro and MedCalc-Bench, where the kind of question largely determines whether thinking helps. On MMLU-Pro, for example, thinking is needed on 50\% of physics questions but on only 9\% of law questions (Table~\ref{tab:subjects}). On MedQA, every question is a clinical vignette, so the question alone says little about whether thinking will help, and the probe after the prefill falls to 0.61 AUROC. After a thinking-off answer, the hidden state also shows whether that answer is right, which raises the AUROC to 0.72. A thinking-off answer takes only 0.32\,s on average, against 174\,s for full thinking, so reading the hidden state after this answer adds almost no latency.

\paragraph{The amount of thinking a question needs varies widely.} Once the model thinks, a harness must decide when to stop. To see how much thinking each question needs, we ask the model for an intermediate answer every 64 thinking tokens and look at when the intermediate answers become right and stay right. For 19\% of the questions that need thinking, the intermediate answers are right from 256 thinking tokens onward. For 18\%, the intermediate answers are still not consistently right after 2,048 thinking tokens (Figure~\ref{fig:properties}c). Any single thinking budget therefore wastes tokens on the questions that the model answers early and cuts off the questions that need longer thinking. Stopping each question as soon as its answer is right and stays right would save 70\% of the thinking tokens on the questions that need thinking, but the point where the answer becomes right and stays right is visible only after thinking ends.

\paragraph{Thinking sometimes turns a right answer into a wrong one.} The intermediate answers also show right answers that full thinking loses. On 9.4\% of questions, two intermediate answers in a row are right, yet the model ends its thinking on a wrong answer. We require two in a row so that a single right intermediate answer, which could be a guess, does not count. Returning a right intermediate answer on the questions where the model ends on a wrong answer would raise accuracy by up to 9.4 points, and stopping thinking at the right intermediate answer would also save time. Recovering the lost right answers requires telling, during thinking, which intermediate answers are right.

\paragraph{Whether an intermediate answer is right is easier to predict after the model generates the answer.} To tell which intermediate answers are right, a harness can read the model's hidden state just before the model generates an intermediate answer or just after. A probe on the hidden state after the answer predicts whether the answer is right with an AUROC of 0.85. A probe on the hidden state before the answer reaches 0.76, and the probe after the answer is more accurate for every model and dataset (Figure~\ref{fig:properties}d). Interestingly, the gap is largest early in thinking, where stopping saves the most time, at 0.18 AUROC after 64 thinking tokens against 0.08 after 1,024. Early in thinking, the model has not yet committed to an answer, so the hidden state before an intermediate answer shows little about which answer the model will give. The hidden state after each intermediate answer is therefore a signal for both when to stop and which answer to return.

\section{HAREES}
\label{sec:harees}

HAREES treats latency as a single budget shared by the efficiency decisions of a frozen reasoning model, and learns the decisions jointly for the highest accuracy at a target latency (Algorithm~\ref{alg:harees}). Each decision reads a probe, a logistic regression on the model's hidden state after an answer.

\begin{figure*}[t]
\centering
\includegraphics[width=\textwidth]{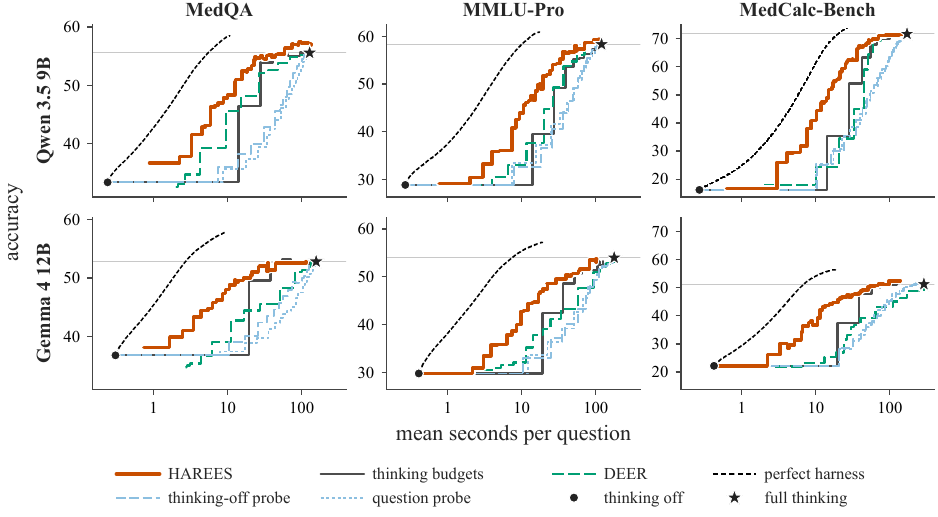}
\caption{Test accuracy against mean latency per question. Each point is the configuration selected for a target latency. The dot is thinking off, the star is full thinking, the gray line marks the accuracy of full thinking, and the perfect harness, an upper bound, makes every decision in hindsight. HAREES is more accurate than every baseline at the same latency, with the largest lead at short latencies.}
\label{fig:main}
\end{figure*}

\begin{algorithm}[t]
\caption{HAREES on one question. $p_{\mathrm{think}}$ predicts whether the question needs thinking, $p_{\mathrm{right}}$ predicts whether an intermediate answer is right, and $r$ scores intermediate answers. The thresholds $\tau_{\mathrm{think}}$ and $\tau_{\mathrm{right}}$, the spacing $s$, the maximum $K$, the score $r$ and the margin $\delta$ are learned jointly. If the model ends thinking before $k$ tokens, $\hat{y}_k$ is the model's final answer.}
\label{alg:harees}
\begin{algorithmic}[1]
\State $\hat{y}_0 \gets$ answer with thinking off
\If{$p_{\mathrm{think}}(\hat{y}_0) \le \tau_{\mathrm{think}}$} \Return $\hat{y}_0$
\EndIf
\For{$k = s, 2s, \ldots, K$}
\State $\hat{y}_k \gets$ intermediate answer after $k$ thinking tokens
\If{$p_{\mathrm{right}}(\hat{y}_k) \ge \tau_{\mathrm{right}}$ or thinking has ended} \textbf{break}
\EndIf
\EndFor
\State $\hat{y}^{*} \gets$ highest-$r$ earlier intermediate answer that differs from $\hat{y}_k$
\If{$r(\hat{y}^{*}) > r(\hat{y}_k) + \delta$} \Return $\hat{y}^{*}$
\EndIf
\State \Return $\hat{y}_k$
\end{algorithmic}
\end{algorithm}

\paragraph{Whether to think.} Only 33\% of questions need thinking, so HAREES first decides whether the model should think at all. The model answers with thinking off, which takes under a second, and a probe on the hidden state after the thinking-off answer predicts the probability that the question needs thinking. HAREES sends the question to thinking only when this probability is above a threshold $\tau_{\mathrm{think}}$, and otherwise returns the thinking-off answer right away.

\paragraph{When to stop and which answer to return.} The amount of thinking a question needs varies widely, so once the model thinks, HAREES decides when to stop. Every $s$ thinking tokens, HAREES asks the model for an intermediate answer, which is generated in parallel with the thinking so that thinking never pauses. A probe on the hidden state after each intermediate answer predicts the probability that the answer is right. Thinking stops at the first intermediate answer whose probability is above a threshold $\tau_{\mathrm{right}}$, or after at most $K$ thinking tokens. Because thinking sometimes turns a right answer into a wrong one, HAREES can return an earlier intermediate answer instead of the latest intermediate answer. HAREES scores each intermediate answer either with the probe that predicts whether the answer is right or with a pairwise probe, trained on pairs of a right and a wrong intermediate answer to the same question. HAREES switches to the highest-scoring earlier answer only when the earlier answer scores more than a margin $\delta$ above the latest intermediate answer, so that small differences in score do not switch the answer. Which score to use, or whether to always return the latest intermediate answer, is one of the hyperparameters that HAREES jointly optimizes.

\paragraph{Joint optimization.} HAREES optimizes all of its hyperparameters for one goal, the highest accuracy of the whole harness at a target latency. The hyperparameters are optimized together because all of the decisions share one latency budget. For example, stopping thinking earlier makes each question that thinks faster, which leaves budget to send more questions to thinking. On the validation split, we search a grid over the thresholds for thinking and for stopping, the spacing of intermediate answers, the maximum number of thinking tokens, the answer score and the margin. For each target latency $T$, we select the configuration with the highest validation accuracy among those whose mean validation latency is at most $T$, and report that configuration on test. Varying $T$ traces the curve of accuracy against latency for HAREES.

\section{Results}
\label{sec:results}

We compare HAREES with the baselines on speed at the accuracy of full thinking and on accuracy at the same latency.

\begin{table}[t]
\centering
\small
\setlength{\tabcolsep}{3pt}
\begin{adjustbox}{max width=\columnwidth}
{\renewcommand{\arraystretch}{1.1}
\begin{tabular}{l cc cc cc c}
\toprule
 & \multicolumn{7}{c}{Speedup over full thinking ($\times$)} \\
\cmidrule(l){2-8}
 & \multicolumn{2}{c}{MedQA} & \multicolumn{2}{c}{MMLU-Pro} & \multicolumn{2}{c}{MedCalc-Bench} & \\
\cmidrule(lr){2-3}\cmidrule(lr){4-5}\cmidrule(lr){6-7}
 & Qwen & Gemma & Qwen & Gemma & Qwen & Gemma & Mean \\
\midrule
\rowcolor{baselinetint}
thinking budget & 1.1 & 1.0 & 1.0 & 1.7 & \textbf{1.2} & 3.9 & 1.4 \\
\rowcolor{baselinetint}
DEER & 1.2 & 1.0 & \textbf{2.2} & 1.0 & 1.0 & 1.0 & 1.2 \\
\rowcolor{baselinetint}
thinking-off probe & 1.0 & 1.2 & 1.2 & 1.1 & 1.0 & 1.1 & 1.1 \\
\rowcolor{baselinetint}
question probe & 1.0 & 1.0 & 1.1 & 1.1 & 1.0 & 1.1 & 1.1 \\
\addlinespace[3pt]
\rowcolor{hareestint}
HAREES & \textbf{4.6} & \textbf{4.5} & 1.7 & \textbf{2.2} & 1.1 & \textbf{5.4} & \textbf{2.8} \\
\specialrule{\heavyrulewidth}{0pt}{0pt}
\end{tabular}}
\end{adjustbox}
\caption{Speedup over full thinking at the accuracy of full thinking, for the fastest configuration of each method that matches that accuracy. Mean is the geometric mean, and bold marks the fastest method in each column. HAREES is the fastest method on average, 1.63 times as fast as the fastest baseline (95\% bootstrap interval 1.60 to 1.66).}
\label{tab:main}
\end{table}

\paragraph{HAREES reaches the accuracy of full thinking 2.8 times as fast.} Across models and datasets, HAREES answers the test questions 2.8 times as fast as full thinking, while the fastest baseline, a thinking budget, is 1.4 times as fast (Table~\ref{tab:main}). On MMLU-Pro with Gemma, for example, a user waits 82 seconds per question instead of 177. When HAREES may be up to 1 point less accurate than full thinking, HAREES is 4.0 times as fast, against 2.4 for the thinking budget (Table~\ref{tab:within1}).

\paragraph{HAREES is more accurate than every baseline at the same latency.} Averaged over latencies between thinking off and full thinking, HAREES is 6 points more accurate than the thinking budget and 7 to 8 points more accurate than DEER, the question probe and the thinking-off probe (Figure~\ref{fig:main}). The lead is largest at mean latencies of a few seconds per question. On MMLU-Pro with Gemma, for example, HAREES reaches 43\% accuracy at 10 seconds per question, while DEER needs 34 seconds to reach the same accuracy. As the mean latency approaches the latency of full thinking, every method thinks on most questions, so the accuracy of every method approaches the accuracy of full thinking.

\paragraph{HAREES outperforms baselines that only skip thinking or only stop early.} The question probe and the thinking-off probe decide whether to think but not when to stop. To match the accuracy of full thinking, the two probe baselines send most questions to thinking, and the model thinks to the end on every question sent to thinking. DEER and the thinking budget decide when to stop but think on every question. DEER stops at the first intermediate answer whose confidence passes a threshold, but DEER's confidence predicts whether an intermediate answer is right less accurately than the probe in HAREES, with an AUROC of 0.62 against 0.86 (Table~\ref{tab:deer}). DEER therefore rarely stops early without losing accuracy. A thinking budget stops every question after the same number of thinking tokens, so a budget short enough to save time also cuts off the questions that need longer thinking.

\section{Analysis}
\label{sec:analysis}

\begin{figure}[t]
\centering
\includegraphics[width=\columnwidth]{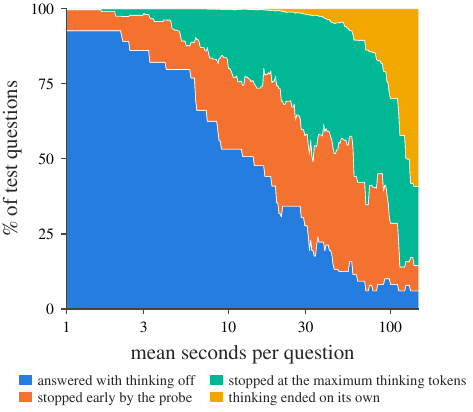}
\caption{How HAREES answers the test questions at each mean latency, averaged over models and datasets. At short latencies, most questions skip thinking. At longer latencies, most questions that think stop early.}
\label{fig:handling}
\end{figure}

We examine where the speedup and the accuracy lead of HAREES come from.

\begin{table}[t]
\centering
\small
\setlength{\tabcolsep}{3pt}
\begin{tabular}{lrr}
\toprule
Variant & $\Delta$ accuracy (points) & Speedup ($\times$) \\
\midrule
HAREES & -- & 2.8 \\
Optimized separately & $-$2.0 & --$^{*}$ \\
Every question thinks & $-$3.3 & 2.4 \\
Latest answer only & $-$0.2 & 2.6 \\
\bottomrule
\end{tabular}
\caption{Variants of HAREES that each change one part, averaged over models and datasets. $\Delta$ accuracy is the change from HAREES at the same latency, averaged over latencies. Speedup is over full thinking at the accuracy of full thinking. Every variant is less accurate than HAREES. $^{*}$Separate optimization does not reach the accuracy of full thinking on 3 of the 6 pairs of model and dataset.}
\label{tab:ablations}
\end{table}

\paragraph{Does optimizing the hyperparameters jointly help?} To test the joint optimization, we optimize the hyperparameters of each decision separately and then combine the hyperparameters. For example, the threshold for stopping is optimized while every question thinks, and the threshold for whether to think is optimized while every question that thinks runs to the end. Averaged over latencies, HAREES is 2.0 points more accurate than separate optimization, and more accurate on every model and dataset (Table~\ref{tab:ablations}). Separate optimization also reaches the accuracy of full thinking on only three of the six pairs of model and dataset. Part of the gain of HAREES over the baselines therefore comes from the joint optimization itself, beyond the decisions that HAREES makes.

\paragraph{Where does HAREES save time?} HAREES saves time on a question either by answering with thinking off or by stopping thinking early. Which of the two saves more time depends on the mean latency (Figure~\ref{fig:handling}). At 5 seconds per question, HAREES answers 80\% of questions with thinking off. As the mean latency grows, HAREES sends more questions to thinking and stops thinking early on most questions sent to thinking. At the accuracy of full thinking, HAREES thinks on 86\% of questions but uses less than half of the thinking tokens of full thinking on each (Table~\ref{tab:decisions}). Removing the decision of whether to think lowers the speedup of HAREES from 2.8 to 2.4 times and the accuracy of HAREES by 3.3 points averaged over latencies (Table~\ref{tab:ablations}). Returning an earlier intermediate answer instead of the latest one adds 0.2 points averaged over latencies at no cost in latency, since it reuses the probe's predictions (Appendix~\ref{app:answer}).

\section{Conclusion}
\label{sec:conclusion}

We studied small reasoning models that can run on consumer hardware, where thinking makes the models more accurate but raises the latency of each answer to several minutes. We find that thinking changes the answer on only a minority of questions, and those questions need very different amounts of thinking. Most of the latency of thinking therefore adds no accuracy, so we formulated the problem as maximizing accuracy at a target latency. We introduced HAREES, a harness around a frozen reasoning model that spends one latency budget across all of the model's efficiency decisions and learns the decisions jointly from the model's hidden states. HAREES reaches the accuracy of full thinking in 36\% of its latency, and learning the decisions jointly gives higher accuracy at the same latency than optimizing each decision on its own. On 9.4\% of questions, thinking turns a right intermediate answer into a wrong final answer, so future work that identifies the right intermediate answer during thinking could yield a harness that is more accurate than full thinking at a fraction of its latency.

\clearpage

\section*{Limitations}
HAREES is designed for a single reasoning model that answers one question at a time on the user's own device. When a server answers many questions at once, batching changes the cost of thinking for each question, so the best allocation of latency could differ. HAREES also relies on telling during thinking whether an intermediate answer is right, which our evaluation supports with English questions that have short answers. For tasks with long outputs, such as code or essays, deciding when to stop would require another way to judge intermediate answers.

\bibliography{references}

\appendix

\section{Additional results}
\label{app:results}

Table~\ref{tab:within1} gives the speedup of each method when its accuracy may be up to 1 point below the accuracy of full thinking. HAREES is the fastest method in every column, tied with DEER in one, and on average 1.51 times as fast as the fastest baseline (95\% bootstrap interval 1.48 to 1.54). Table~\ref{tab:deer} compares how accurately the probe in HAREES and the confidence of DEER predict whether an intermediate answer is right, and the probe is more accurate on every model and dataset. Table~\ref{tab:decisions} gives how often each method thinks and how many thinking tokens each method uses.

\begin{table}[H]
\centering
\small
\setlength{\tabcolsep}{3pt}
\begin{adjustbox}{max width=\columnwidth}
{\renewcommand{\arraystretch}{1.1}
\begin{tabular}{l cc cc cc c}
\toprule
 & \multicolumn{7}{c}{Speedup over full thinking ($\times$)} \\
\cmidrule(l){2-8}
 & \multicolumn{2}{c}{MedQA} & \multicolumn{2}{c}{MMLU-Pro} & \multicolumn{2}{c}{MedCalc-Bench} & \\
\cmidrule(lr){2-3}\cmidrule(lr){4-5}\cmidrule(lr){6-7}
 & Qwen & Gemma & Qwen & Gemma & Qwen & Gemma & Mean \\
\midrule
\rowcolor{baselinetint}
thinking budget & 2.4 & 2.8 & 1.7 & 2.3 & 1.5 & 5.1 & 2.4 \\
\rowcolor{baselinetint}
DEER & 1.8 & 1.2 & 2.2 & 1.3 & \textbf{1.9} & 1.0 & 1.5 \\
\rowcolor{baselinetint}
thinking-off probe & 1.2 & 1.3 & 1.4 & 1.3 & 1.1 & 1.3 & 1.3 \\
\rowcolor{baselinetint}
question probe & 1.2 & 1.2 & 1.3 & 1.2 & 1.1 & 1.4 & 1.2 \\
\addlinespace[3pt]
\rowcolor{hareestint}
HAREES & \textbf{5.5} & \textbf{6.1} & \textbf{2.7} & \textbf{3.7} & \textbf{1.9} & \textbf{5.9} & \textbf{4.0} \\
\bottomrule
\end{tabular}}
\end{adjustbox}
\caption{Speedup over full thinking for the fastest configuration of each method within 1 point of the accuracy of full thinking. Mean is the geometric mean, and bold marks the fastest method in each column.}
\label{tab:within1}
\end{table}

\begin{table}[H]
\centering
\small
\begin{tabular}{llrr}
\toprule
Dataset & Model & HAREES & DEER \\
\midrule
MedQA & Qwen & 0.80 & 0.62 \\
MedQA & Gemma & 0.78 & 0.56 \\
MMLU-Pro & Qwen & 0.87 & 0.71 \\
MMLU-Pro & Gemma & 0.86 & 0.62 \\
MedCalc-Bench & Qwen & 0.90 & 0.76 \\
MedCalc-Bench & Gemma & 0.90 & 0.53 \\
\midrule
All & & 0.86 & 0.62 \\
\bottomrule
\end{tabular}
\caption{AUROC for predicting whether an intermediate answer is right, for the probe in HAREES and the confidence of DEER.}
\label{tab:deer}
\end{table}

\begin{table}[H]
\centering
\small
\setlength{\tabcolsep}{4pt}
\begin{tabular}{lrrrr}
\toprule
& \multicolumn{2}{c}{Same accuracy} & \multicolumn{2}{c}{All latencies} \\
\cmidrule(lr){2-3}\cmidrule(lr){4-5}
Method & \% think & Tokens & \% think & Tokens \\
\midrule
Question probe & 94 & 5,267 & 14 & 5,440 \\
Thinking-off probe & 86 & 5,495 & 13 & 5,593 \\
DEER & 100 & 4,679 & 68 & 1,047 \\
Thinking budget & 100 & 3,725 & -- & -- \\
HAREES & 86 & 2,464 & 42 & 1,750 \\
\bottomrule
\end{tabular}
\caption{Share of questions sent to thinking and mean thinking tokens per question sent to thinking, at the accuracy of full thinking and averaged over latencies. A thinking budget has no value averaged over latencies, because a budget sends every question or no question to thinking.}
\label{tab:decisions}
\end{table}

Table~\ref{tab:subjects} gives the share of MMLU-Pro test questions that need thinking in each subject. The share ranges from 8\% to 61\% across subjects, so the subject of a question already shows much of whether thinking will help.

\begin{table}[H]
\centering
\small
\caption{Share of MMLU-Pro test questions that need thinking, by subject, in percent. A question needs thinking when the model answers it wrong with thinking off and right after full thinking.}
\label{tab:subjects}
\begin{tabular}{lrrr}
\toprule
Subject & Questions & \begin{tabular}[b]{@{}r@{}}Qwen\\3.5 9B\end{tabular} & \begin{tabular}[b]{@{}r@{}}Gemma\\4 12B\end{tabular} \\
\midrule
Business & 66 & 61 & 44 \\
Physics & 112 & 47 & 52 \\
Chemistry & 97 & 51 & 42 \\
Math & 116 & 46 & 40 \\
Engineering & 83 & 48 & 36 \\
Computer science & 33 & 33 & 24 \\
Other & 72 & 19 & 22 \\
Biology & 61 & 16 & 15 \\
Economics & 71 & 18 & 14 \\
Health & 64 & 19 & 12 \\
History & 29 & 17 & 7 \\
Philosophy & 40 & 8 & 15 \\
Psychology & 65 & 14 & 8 \\
Law & 91 & 10 & 8 \\
\bottomrule
\end{tabular}
\end{table}

\section{Returning an earlier intermediate answer}
\label{app:answer}

When thinking stops, HAREES can return an intermediate answer from earlier in the thinking instead of the latest intermediate answer, since thinking sometimes turns a right answer into a wrong one. Choosing the answer adds no latency, because HAREES scores each intermediate answer with the probe predictions it already computes to decide when to stop. If HAREES always returns the latest intermediate answer, HAREES is 2.6 instead of 2.8 times as fast as full thinking at the accuracy of full thinking, and 0.2 points less accurate averaged over latencies (Table~\ref{tab:ablations}). The gain is small next to the up to 9.4 points available on the questions where the model ends its thinking on a wrong answer after a right intermediate answer (Section~\ref{sec:properties}), so better answer choice is a direction for future work.

\end{document}